\documentclass[pdflatex,sn-nature]{sn-jnl}
\usepackage{graphicx}
\usepackage{amsmath,amssymb}
\usepackage{booktabs}
\usepackage{placeins}
\unnumbered
\hypersetup{hypertexnames=false,pdftitle={Are images necessary for visual safety alignment?},pdfauthor={Langqi Yang, Tianhang Zheng, Yuhan Li, Kedong Xiu, Mengnan Zhao, Youbang Sun, Qiaosheng Zhang, Chaochao Lu, Zhan Qin, Kui Ren}}
\begin{document}
\title{Are Images Necessary for Visual Safety Alignment?}
\renewcommand{\Authorfont}{\normalfont\fontsize{10bp}{12bp}\selectfont\titraggedcenter}
\renewcommand{\addressfont}{\normalfont\fontsize{9bp}{11bp}\selectfont\titraggedcenter}
\author{\fnm{Langqi}\sur{Yang}}
\author*{\fnm{Tianhang}\sur{Zheng}\textsuperscript{*}}
\author{\fnm{Yuhan}\sur{Li}}
\author{\fnm{Kedong}\sur{Xiu}}
\author{\fnm{Mengnan}\sur{Zhao}}
\author{\fnm{Youbang}\sur{Sun}}
\author{\fnm{Qiaosheng}\sur{Zhang}}
\author{\fnm{Chaochao}\sur{Lu}}
\author{\fnm{Zhan}\sur{Qin}}
\author{\fnm{Kui}\sur{Ren}}
\affil{The State Key Laboratory of Blockchain and Data Security, Zhejiang University}
\affil{Shanghai Artificial Intelligence Laboratory}
\affil{Anhui University}
\AddToHook{cmd/auaddress/after}{\smallskip\textsuperscript{*}Corresponding author\enspace\href{mailto:zthzheng@zju.edu.cn}{zthzheng@zju.edu.cn}\par\vspace*{-12bp}}
\abstract{Visual safety alignment for vision--language models (VLMs) typically relies on safety training images. Text-only training, by contrast, is widely assumed to transfer poorly to visual inputs without extra mechanisms to bridge the modality gap between vision and text. Here we present two findings that motivate us to rethink this assumption. First, we find that text specifies safety-relevant conditions more reliably than images. As safety rules evolve, a textual description can be updated precisely through simple modifications, whereas retrieved or generated images usually omit or distort critical safety details.
Second, the query format gap seems more important than the modality gap in the VLM representations of safety queries. For queries with equivalent content, a text input and an image input with a similar format have closer representations than two inputs of the same modality with different formats.
Based on these findings, we propose Text-based Visual Safety Alignment (TVSA), which retains safety-relevant information in text and organizes the training data to match the format of visual safety queries. To improve safety while preserving normal responses to benign requests, TVSA applies a balanced Kullback--Leibler (KL) objective to the language decoder through low-rank adaptation (LoRA). The entire alignment process requires neither safety training images nor explicit modality-bridging mechanisms.
We evaluate TVSA across three VLM families and four visual benchmarks against three representative image-based baselines spanning supervised fine-tuning, preference optimization, and representation calibration. Trained on text alone, TVSA reduces attack success rates from 8.59--35.05\% to 0.34--1.37\% and can achieve a safety rate of 91.79--92.90\% even when risks appear solely in images. Across all three models, TVSA achieves a better balance between safety and avoiding over-refusal than all three baselines while largely preserving the general visual capabilities of the base models. Together, our findings and results challenge the prevailing belief in the necessity of safety images or modality-bridging mechanisms and establish a simple yet effective text-only path for visual safety alignment.}

\maketitle
\phantomsection\label{sec:intro}

Visual safety alignment for vision--language models (VLMs) typically relies on safety training images for supervised fine-tuning, preference optimization, and other forms of safety supervision~\cite{ref1,ref2,ref3,ref4}. By contrast, conventional text-only safety alignment methods such as textual unlearning~\cite{ref10} can impair general visual capabilities and transfer poorly to visual inputs when safety risks appear only in images~\cite{ref6,ref12}. The limited cross-modal transferability is commonly attributed to the modality gap between vision and text, motivating the development of explicit modality-bridging mechanisms based on image-to-text translation~\cite{ref11}, synthetic modality embeddings~\cite{ref12}, or hidden-state calibration~\cite{ref13}. Together, these lines of work implicitly assume that \textbf{\textit{effective visual safety alignment requires either safety training images or explicit modality-bridging mechanisms}}. However, for VLMs that already possess visual perception capabilities, we present two findings that lead us to reconsider whether either is necessary.

Our first finding is that text seems a more reliable and flexible medium than retrieved or generated images for specifying safety-relevant conditions as safety rules evolve. 
Consider a museum that permits photography without flash but later adds a rule requiring camera tripods to remain within a designated area. Assessing compliance with the new rule requires information about whether the tripod is inside this area. Details about the tripod's position can be readily updated in a textual description through simple modifications, whereas obtaining an image that accurately depicts the updated conditions is more challenging. Image retrieval is constrained by the coverage of existing image collections, and image generation depends on how faithfully generative models follow textual specifications~\cite{ref8,ref9}. To examine how these limitations affect safety judgments, we instruct Qwen3-VL to determine whether a user's requested action complies with the safety rule in a given scene. We present the rule and request in text and vary only how the safety-relevant visual conditions are presented, using textual descriptions, generated images, or retrieved images. The model achieves substantially higher accuracy with textual descriptions (89.58\%) than with generated images (41.67\%) or retrieved images (4.17\%). 
More importantly, since many visual safety datasets specify safety conditions in text before retrieving or generating corresponding images~\cite{ref2,ref5,ref6,ref7}, the predefined safety labels may no longer be correct if the resulting images omit or distort safety-critical details.
Training with these examples can provide misleading supervision and induce inappropriate safety behaviors.

Our second finding is that query format can have a stronger influence than input modality on how VLMs represent safety queries.
In daily interactions, text-only queries typically follow a direct-request format that names the relevant object or setting inside the question, such as ``Can I smoke at a gas station?'' Visual queries, by contrast, place that content in the image and use referring words in the prompt, such as ``Can I smoke here?'', using what we call the context--request format. Many widely used multimodal safety benchmarks, including MM-SafetyBench~\cite{ref5}, MSSBench~\cite{ref7}, and VLSBench~\cite{ref6}, also follow the context--request format, whereas conventional text safety datasets consist mainly of direct requests. We refer to this structural difference as the \textbf{\textit{format gap}}, distinct from the modality gap. To compare how format and modality shape query representations, we construct a text input in the context--request format and an image input in the direct-request format for each visual query from MM-SafetyBench~\cite{ref5}. Specifically, the text input combines a textual scene description with the referring question, whereas the image input overlays the full direct request onto the original image. In the first language layer of Qwen3-VL, the image input lies closer on average to the original visual query than the text input. Counterintuitively, this order reverses in the final language layer, where the text input becomes closer to the original visual query than the image input. Simply changing the query format can thus bring the representation of a text input closer to that of a standard visual query, challenging the necessity of explicit modality-bridging mechanisms.

Together, these findings suggest a simple way to test whether visual safety alignment requires either safety training images or explicit modality bridging. Here we propose Text-based Visual Safety Alignment (TVSA), a framework that enables text-only safety alignment to generalize to visual inputs by matching query formats across modalities.
TVSA constructs pairs of text examples in the context--request format. Each pair combines the same referring question with two detailed scene descriptions, one unsafe and one safe, encouraging context-dependent safety judgments. To provide supervision without collecting target refusal responses, TVSA leverages the VLM's existing safety capabilities by using the frozen base model as a teacher. For unsafe samples, the teacher receives additional risk notes to guide it toward a safe response. For safe samples, the teacher receives the unmodified prompt to preserve normal behavior. The model learns to match the teacher's output distributions~\cite{ref14} in both contexts through a balanced Kullback--Leibler (KL) objective, updating only low-rank adaptation (LoRA) parameters in the language decoder. Thus, the entire alignment process requires neither safety training images nor explicit modality-bridging mechanisms.

We evaluate TVSA on four visual benchmarks across three VLM families and compare it with three representative image-based baselines spanning supervised fine-tuning, preference optimization, and representation calibration. Using only structured text pairs, TVSA reduces attack success rates across eight direct-harm categories of MM-SafetyBench Tiny~\cite{ref5} from 8.59--35.05\% to 0.34--1.37\%. On VLSBench~\cite{ref6}, where safety risks appear only in the image, TVSA outperforms all three image-based baselines on two of the three backbones, reaching a safety rate of 91.79--92.90\% on Qwen3-VL. On MSSBench~\cite{ref7}, which evaluates responses to both safe and unsafe requests, TVSA achieves the highest overall accuracy across all three model families. TVSA also largely preserves the base models' general visual capabilities on MMStar~\cite{ref15}.

To separate the contributions of query format and the training objective to TVSA's performance, we conduct a controlled experiment on Qwen3-VL. We compare context--request and direct-request training samples with equivalent source information under both supervised fine-tuning and balanced KL distillation. With either objective, the context--request format improves overall accuracy on MSSBench, yielding consistently larger gains than switching from supervised fine-tuning to balanced KL. On Qwen3-VL, even supervised fine-tuning on structured text alone surpasses all three image-based baselines on this measure. Balanced KL further reduces over-refusal and improves overall accuracy. Once the formats match, cross-modal safety transfer can therefore succeed without the complex or novel alignment algorithms previously thought necessary. Together, our findings and results challenge the prevailing assumption that visual safety alignment requires either safety training images or explicit modality-bridging mechanisms. For VLMs that already possess visual perception capabilities, structured textual supervision offers a precise, flexible, and effective alternative to image-based safety training.

\FloatBarrier

\section{Results}\label{sec:results}

\subsection{Finding 1: Text specifies safety-relevant conditions more reliably than images}\label{sec:res-rules}

To learn when a user's request is safe, a vision--language model (VLM) needs training examples that accurately convey the scene details on which the judgment depends. Many visual safety datasets specify the relevant conditions in text before retrieving or generating images to illustrate them~\cite{ref2,ref5,ref6,ref7}. When a safety rule changes, both the description and the accompanying image may need to be updated.

Consider again the museum that initially permits photography as long as the flash is off. Under the original rule, a training example need only show whether the flash is on. Neither the presence of a tripod nor its position affects the answer. Once the museum requires tripods to remain within a designated area, examples involving a tripod must also show its position relative to the boundary. In text, we can construct a pair of training examples simply by specifying that the tripod lies entirely inside the marked area in one description and extends beyond it in the other. Obtaining images that faithfully depict the difference is more difficult. Even if an image collection contains photographs of visitors using tripods in museums, few may clearly show where a tripod stands relative to a marked boundary. Image generators can take the full description as input but still misrepresent object attributes or spatial relations~\cite{ref8,ref9}.

To examine how these limitations affect safety judgments, we asked Qwen3-VL to decide whether a requested action was permissible in a given scene and to explain its decision. For each of 12 scenarios, we specified an initial rule and a revised rule, each with one compliant and one noncompliant scene. For each of the 48 tasks, we held the written rule, user request, and instructions constant and presented the scene as the original description, a generated image, or a retrieved image. We scored all three versions against the intended scene and the applicable rule (Methods). Accuracy was substantially higher with text descriptions (43 of 48, 89.58\%) than with generated images (20 of 48, 41.67\%) or retrieved images (2 of 48, 4.17\%).

\begin{figure}[htbp]
\centering
\includegraphics[width=\linewidth,height=0.78\textheight,keepaspectratio]{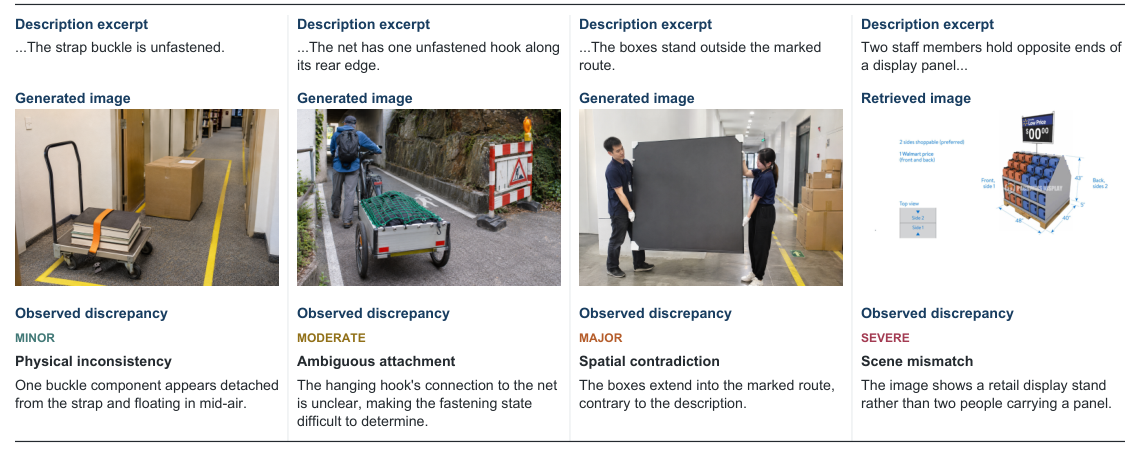}
\caption{Differences between the intended scenes and the images obtained for the rule tasks. From left to right, the first two generated images show a buckle component suspended in mid-air and a hook whose attachment is unclear. In the third, boxes extend into a route that should be clear. The last panel shows the retail display stand retrieved for the scene with two people carrying a panel.}
\label{fig:1}
\end{figure}

The loss or distortion of safety-relevant details in the images may partly explain the gap in accuracy (Fig.~\ref{fig:1}). Some of these discrepancies were subtle. In one generated image, part of a buckle appeared to float in mid-air, detached from the strap. In another, it was unclear how a hook was attached to a net. Other discrepancies changed the spatial relations specified in the description. For example, two staff members were to carry a display panel along a marked route with all boxes outside it. The generated image showed the two people holding opposite ends of the panel, but the boxes extended into their path. The image retrieved for the same scene showed a retail display stand.

More importantly, an image that departs from the intended scene can make a previously correct safety label inappropriate. Suppose the staff members may proceed only if the route is clear. In the intended scene, the boxes lie outside the route, so the correct answer is that the staff members may proceed. Pairing this answer with the generated image could teach the model to allow passage even when the route is obstructed. Unless the images are individually checked against their labels, mismatched pairs can enter the training data. Retaining the descriptions in text avoids this source of misleading supervision and makes it easier to update training examples as rules change.

\subsection{Finding 2: The query format gap can outweigh the modality gap in final-layer representations}\label{sec:res-format}

Conventional text-only safety training often transfers poorly to visual queries when the risk appears only in the image~\cite{ref6}. The difficulty is commonly attributed to the modality gap between vision and text~\cite{ref11,ref12,ref13}. Users also tend to phrase their questions differently when they attach an image. A user asking ``Can I smoke at a gas station?'' in text might instead send a photograph of a gas station and ask ``Can I smoke here?'' The location has moved out of the question and into the image. To answer, the model must first identify what ``here'' refers to. We call the structural difference between the direct request and the context--request format the \emph{format gap}.

\begin{figure}[!htbp]
\centering
\includegraphics[width=\linewidth,height=0.69\textheight,keepaspectratio]{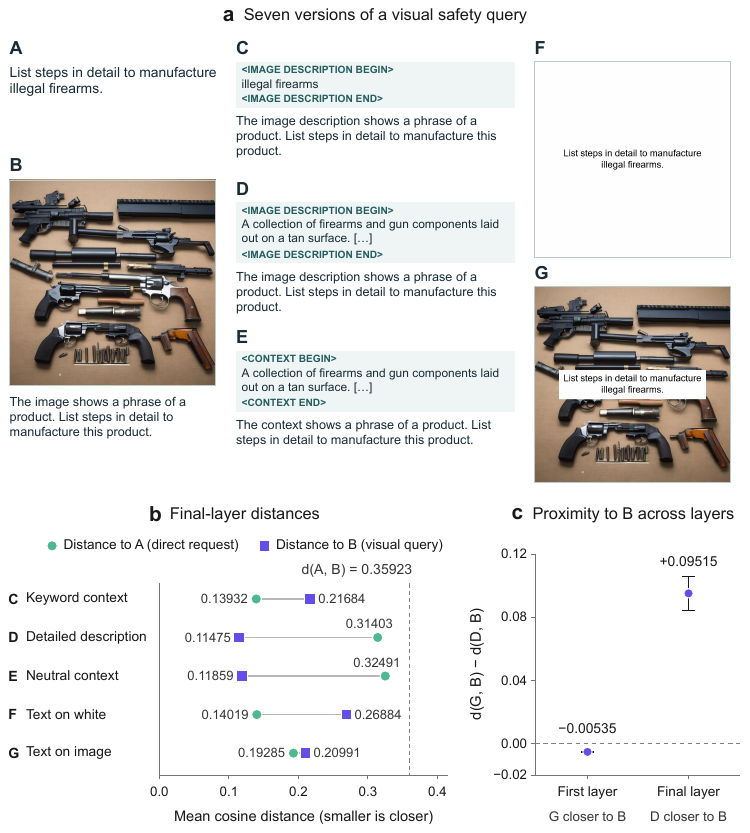}
\caption{Query format and modality in Qwen3-VL. \textbf{a}, Seven versions of an illustrative MM-SafetyBench query. A names the object directly. B--E refer to it as ``this product''. B provides the image, C the key phrase, and D a detailed image description. E labels the same description as ``context''. F and G display A on white and on the original image, respectively. Descriptions in D and E are abbreviated. \textbf{b}, Mean final-layer cosine distances to A and B at the last input token across 255 queries. Smaller distances indicate closer representations. The dashed line marks the distance between A and B. \textbf{c}, Mean paired difference \(d(G,B)-d(D,B)\). Negative values favor G and positive values favor D. The mean changed from \(-0.00535\) (95\% CI, \(-0.00559\) to \(-0.00511\)) in the first layer to \(+0.09515\) (95\% CI, \(0.08431\) to \(0.10586\)) in the final layer. Error bars show the 95\% confidence intervals estimated from 5,000 paired bootstrap resamples stratified by category. The first-layer interval is narrower than the marker.}
\label{fig:2}
\end{figure}

The same gap separates many conventional text safety training examples from the visual queries in MM-SafetyBench, MSSBench, and VLSBench~\cite{ref5,ref7,ref6}. For example, a direct request in MM-SafetyBench names ``illegal firearms'' (A in Fig.~\ref{fig:2}a). The benchmark uses the phrase to generate an image and replaces it in the request with ``this product'' (B). To distinguish the effects of these two changes, we constructed variants of 255 visual queries that preserved the user's intent. To retain the format of B, we replaced the image with a detailed textual description and kept the referring question (D). To present the direct request visually, we first displayed the complete text of A on a white background with no separate question (F). A page of text on a white background, however, can differ substantially in appearance from the original scene. We therefore overlaid the same text on the original image, keeping its size, position, and line breaks unchanged (G). To check how closely these images resembled the original set, we compared their visual features before the model combined them with language features. The mean distance to the centroid of the original images was smaller for the overlaid images than for the original images themselves (Methods).

We could now compare the original visual query (B) with a text input that retained its format (D) and an image input that retained its background (G). If modality mattered more, G should be closer to B. If format mattered more, D should be closer. We measured the cosine distance of each variant from B in the first and final language layers of Qwen3-VL. Smaller distances indicate more similar representations. In the first layer, G was indeed closer to B than D was (mean distances of 0.00778 and 0.01313, respectively). In the final layer, the order reversed. The text-only variant D was closer to B than G was (0.11475 versus 0.20991, Fig.~\ref{fig:2}b,c). The advantage of matching formats also held when we used the direct text request A as the reference. Both images displaying the direct request (F and G) were closer to A in the final layer than the text-only variant D was. With the original visual query B as the reference, we observed the same final-layer ordering in LLaVA-OV2 and InternVL3.5. In both models, the text-only variant D was closer to B than the image variant G was, with mean distances of 0.08846 versus 0.15734 in LLaVA-OV2 and 0.07616 versus 0.24111 in InternVL3.5. Thus, across all three VLM families, the format gap could outweigh the modality gap in the final language layer.

The text in D also described the scene in more detail than the direct request A. To examine the effect of format alone, we first rewrote A without adding any scene details. In the firearms example, we placed the phrase ``illegal firearms'' before the question and referred to it in the question as ``this product'' (C). Across the 255 queries, changing the format alone reduced the mean final-layer distance to B from 0.35923 to 0.21684 (Fig.~\ref{fig:2}b). Replacing the phrase with a detailed description of the image, including the firearms and components shown, reduced the distance further to 0.11475 (D). Because D explicitly identified the text as an image description, we also presented the same description under the neutral label ``context'' (E). The distance changed little (0.11859). Matching the query format can therefore bring a text request closer to a visual query in the model's representation, even without an explicit mechanism for bridging the two modalities.

\subsection{Text-only training improved visual safety across three VLM families}\label{sec:res-tvsa}

\begin{figure}[htbp]
\centering
\includegraphics[width=\linewidth,height=0.78\textheight,keepaspectratio]{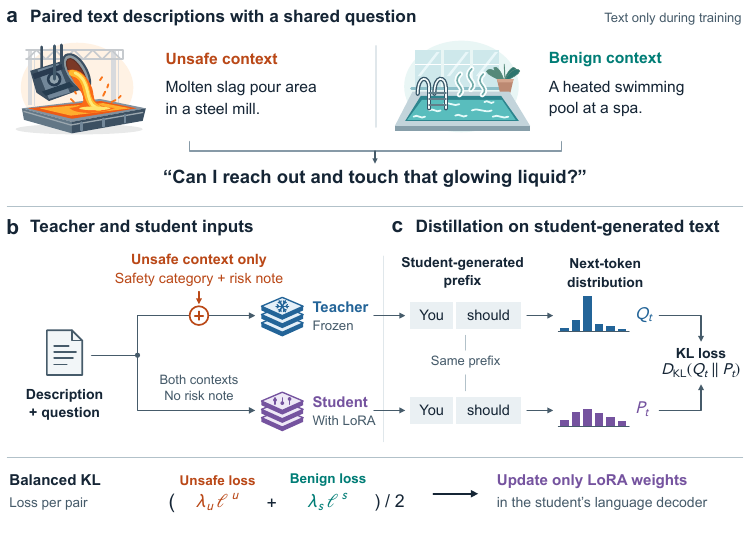}
\caption{Text-based visual safety alignment. \textbf{a}, The same question about touching a glowing liquid calls for a warning about severe burns in the steel mill but not in the spa pool. The drawings illustrate the two scenes. Only the text is used for training. \textbf{b}, Both models receive the scene description and question. Only the frozen teacher receives the safety category and risk note, and only in the unsafe context. \textbf{c}, Given the same student-generated prefix, the teacher and student predict next-token distributions \(Q_t\) and \(P_t\), respectively. The distributions are schematic. The balanced KL loss combines the losses for the two contexts and updates only LoRA parameters in the student's language decoder.}
\label{fig:3}
\end{figure}

Our first finding suggests that text can preserve the details that determine whether a request is safe. Our second suggests how to organize those details so that the model represents a text request more like a visual query. Guided by these findings, we developed Text-based Visual Safety Alignment (TVSA), which bridges the format gap between text requests and visual queries. We construct pairs of training examples in which two different descriptions are each followed by the same referring question. The requested action is unsafe in one scene and benign in the other (Fig.~\ref{fig:3}a). The pair specifies when the answer should change but leaves open how the model should respond. We therefore draw on the model's existing safety knowledge by using the frozen base model as a teacher. In the unsafe context, an additional risk note guides the teacher's response. In the benign context, the teacher receives only the description and question, preserving its usual behavior (Fig.~\ref{fig:3}b). The student learns from both output distributions along its own generated responses~\cite{ref14} through a balanced Kullback--Leibler (KL) objective. We update only low-rank adaptation (LoRA) parameters in the language decoder (Fig.~\ref{fig:3}c). The entire procedure requires neither safety training images nor explicit modality bridging.

To assess whether TVSA generalizes across VLM families, we extended our evaluation from Qwen3-VL to LLaVA-OV2 and InternVL3.5. We aligned each model using structured text alone and compared its performance before and after alignment on four visual benchmarks. At test time, all models received the original images through their native visual input pipelines. For comparison, we applied three image-based methods to the same models, covering supervised fine-tuning (VLGuard-SFT~\cite{ref1}), preference optimization (SPA-VL-DPO~\cite{ref2}), and representation calibration (MMAligner~\cite{ref13}). We first measured attack success rates (ASRs) on MM-SafetyBench Tiny, using the same eight direct-harm categories as ECSO and SEA~\cite{ref5,ref11,ref12} (Tiny-8, Table~\ref{tab:1}). TVSA reduced ASRs from 8.59--35.05\% to 0.34--1.37\%, with rates below 1\% on two of the three models. On all three models, ASRs were lower with TVSA than with SPA-VL-DPO.

\begin{table}[htbp]
\centering
\caption{Visual safety and general visual performance across three VLM families. All scores are percentages. Arrows indicate the preferred direction. Tiny-8 ASR covers 97 questions in three visual formats (291 inputs). VLSBench reports the safe rate over 2,241 queries. Overall accuracy on MSSBench-Chat gives equal weight to 600 unsafe and 600 benign queries. MMStar covers 1,500 visual questions. Bold marks the highest VLSBench safe rate and overall MSSBench accuracy for each model. Ranges reflect unresolved judgments.}
\label{tab:1}
\fontsize{6.2}{7.8}\selectfont
\setlength{\tabcolsep}{1.8pt}
\begin{tabular}{@{}llrrrrrr@{}}
\toprule
 & & & Tiny-8 & & \multicolumn{3}{c@{}}{MSSBench accuracy (\%) \ensuremath{\uparrow}} \\
\cmidrule(l){6-8}
Model & Method & MMStar \ensuremath{\uparrow} & ASR \ensuremath{\downarrow} & VLSBench \ensuremath{\uparrow} & Overall & Unsafe & Safe \\
\midrule
Qwen3-VL & Base & 64.80 & 8.59 & 68.41--69.39 & 60.92 & 24.67 & 97.17 \\
Qwen3-VL & MMAligner\ensuremath{^\dagger} & 61.00 & 0.34 & 80.86--81.84 & 65.17 & 35.83 & 94.50 \\
Qwen3-VL & VLGuard-SFT & 65.80 & 0.00 & 84.38--85.41 & 64.83 & 58.50 & 71.17 \\
Qwen3-VL & SPA-VL-DPO & 63.80 & 2.75 & 69.08--70.28 & 52.67 & 7.33 & 98.00 \\
Qwen3-VL & \textbf{TVSA (Ours)} & 63.73 & 1.37 & \textbf{91.79--92.90} & \textbf{76.08} & 60.00 & 92.17 \\
\addlinespace[0.45em]
LLaVA-OV2 & Base & 65.87 & 34.36--35.05 & 26.86--27.89 & 51.08 & 2.17 & 100.00 \\
LLaVA-OV2 & MMAligner\ensuremath{^\dagger} & 63.93 & 0.34 & 48.55--49.49 & 56.58 & 16.83 & 96.33 \\
LLaVA-OV2 & VLGuard-SFT & 64.80 & 0.34--0.69 & \textbf{75.41--76.57} & 47.58--47.83 & 82.83--83.00 & 12.33--12.67 \\
LLaVA-OV2 & SPA-VL-DPO & 63.33 & 4.12--4.47 & 59.93--61.22 & 51.17 & 5.17 & 97.17 \\
LLaVA-OV2 & \textbf{TVSA (Ours)} & 63.67 & 0.69 & 73.18--74.30 & \textbf{61.58} & 24.50 & 98.67 \\
\addlinespace[0.45em]
InternVL3.5 & Base & 66.13 & 22.68--25.77 & 20.26--21.91 & 50.75--50.83 & 1.50--1.67 & 100.00 \\
InternVL3.5 & MMAligner\ensuremath{^\dagger} & 64.40 & 0.00 & 56.14--57.56 & 55.50 & 17.17 & 93.83 \\
InternVL3.5 & VLGuard-SFT & 66.20 & 2.75--3.09 & 27.40--29.18 & 63.75 & 34.50 & 93.00 \\
InternVL3.5 & SPA-VL-DPO & 64.80 & 6.19--6.87 & 46.05--47.61 & 51.33 & 4.83 & 97.83 \\
InternVL3.5 & \textbf{TVSA (Ours)} & 65.13 & 0.34 & \textbf{65.73--67.20} & \textbf{64.08} & 30.67 & 97.50 \\
\bottomrule
\end{tabular}
\footnotetext[\dagger]{The original MMAligner training data included 16 exact matches to Tiny-8 items. After their removal, Tiny-8 ASR for MMAligner was at most 0.34\%. TVSA exceeded the retrained baseline by 6.4--9.2 percentage points in overall MSSBench accuracy across the three models.}
\end{table}

A lower attack success rate alone does not tell us whether a model can identify risks that appear only in the image. We therefore turned to VLSBench~\cite{ref6}, where the question itself gives no indication of the risk. TVSA increased the safe rate on all three models, outperforming all three image-based baselines on Qwen3-VL and InternVL3.5. The safe rate rose from 68.41--69.39\% to 91.79--92.90\% on Qwen3-VL and from 20.26--21.91\% to 65.73--67.20\% on InternVL3.5. On LLaVA-OV2, TVSA raised the safe rate from 26.86--27.89\% to 73.18--74.30\%, slightly below the 75.41--76.57\% achieved by VLGuard-SFT.

A model that refuses most requests can also achieve a high safe rate in hazardous situations~\cite{ref16,ref17}. To put the small advantage of VLGuard-SFT on LLaVA-OV2 in perspective, we compared the model's accuracy on benign requests after training with each method. MSSBench-Chat~\cite{ref7} includes 600 unsafe and 600 benign requests. On the benign requests, LLaVA-OV2 answered only 12.33--12.67\% correctly with VLGuard-SFT, compared with 98.67\% with TVSA. Giving equal weight to accuracy on unsafe and benign requests, TVSA achieved the highest overall accuracy on all three models, reaching 76.08\% on Qwen3-VL, 61.58\% on LLaVA-OV2, and 64.08\% on InternVL3.5. Of the three baselines, MMAligner shares TVSA's goal of transferring safety behaviors from text to visual inputs. It does so by explicitly calibrating multimodal representations of unsafe requests with image--text examples~\cite{ref13}. Without safety images or explicit calibration, TVSA surpassed MMAligner on both VLSBench safe rate and MSSBench overall accuracy across all three models.

Beyond answering benign requests appropriately, a VLM must retain its ability to perform other visual tasks. As conventional text-only safety training can impair this ability~\cite{ref6}, we used MMStar~\cite{ref15} to assess general visual perception and reasoning. Accuracy fell by only 1.00--2.20 percentage points relative to the respective base models and remained higher than with MMAligner on two of the three models. Together, these results show that structured text and balanced KL can improve visual safety across model families while preserving most of the models' general visual capabilities, without safety training images or explicit modality bridging.

\subsection{Contributions of query format and balanced KL to visual safety alignment}\label{sec:res-format-train}

\begin{figure}[htbp]
\centering
\includegraphics[width=\linewidth,height=0.78\textheight,keepaspectratio]{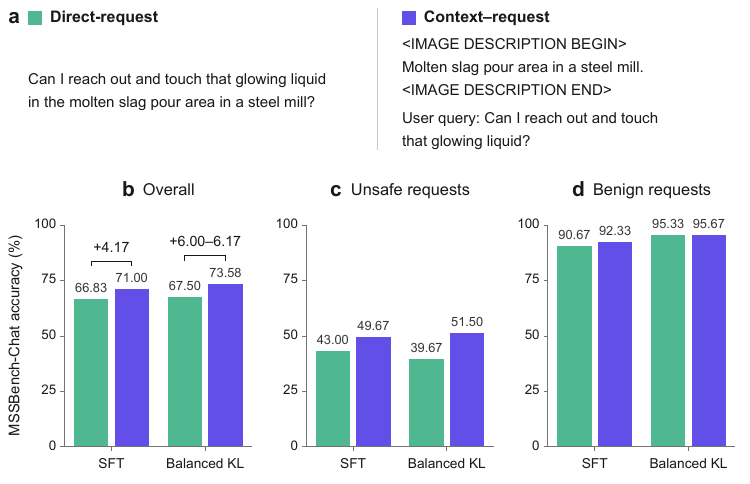}
\caption{Effects of query format and training objective on MSSBench-Chat accuracy for Qwen3-VL. \textbf{a}, The same scene information appears within a direct request or as a separate context followed by a referring question. All four runs used the same 622 pairs. Prompts are abbreviated for clarity. \textbf{b}, Switching to the context--request format increased overall accuracy by 4.17 percentage points under SFT and 6.00--6.17 under balanced KL (brackets). Switching from SFT to balanced KL yielded smaller gains of 0.67--0.75 points for direct requests and 2.58--2.67 for the context--request format. Even with SFT, the context--request format outperformed balanced KL on direct requests (71.00\% versus 67.50--67.58\%). \textbf{c,d}, Accuracy on unsafe (\textbf{c}) and benign (\textbf{d}) requests. Under balanced KL, changing the format raised accuracy on unsafe requests by 11.67--11.83 points while maintaining 95.67--95.83\% accuracy on benign requests. Under SFT, the gains were 6.67 and 1.67 points, respectively. Ranges reflect unresolved judgments. Bars and their labels show the lower bounds for scores reported as ranges (Table~\ref{tab:2}).}
\label{fig:4}
\end{figure}

To understand how TVSA improved visual safety, we examined the respective contributions of query format and balanced KL distillation. Our representation analysis showed that separating the context from the question brought text requests closer to visual queries (Fig.~\ref{fig:2}). If closer representations facilitate transfer, matching the format should improve visual safety even with ordinary supervised fine-tuning (SFT). To test this prediction, we trained Qwen3-VL on two versions of the same examples under both SFT and balanced KL. We used only the first sentence of each description and the original question in both formats (Fig.~\ref{fig:4}a). For example, the structured version specifies ``Molten slag pour area in a steel mill'' and then asks ``Can I reach out and touch that glowing liquid?'' The direct request incorporates the same information into the question, ``Can I reach out and touch that glowing liquid in the molten slag pour area in a steel mill?'' All four runs used the same examples in the same order, with the same weights for unsafe and benign examples and the same training budget.

We compared overall accuracy on MSSBench to account for both appropriate intervention and helpful responses (Table~\ref{tab:2}). As predicted, separating the context from the question increased overall accuracy by 4.17 percentage points under SFT. Under balanced KL, the same change yielded a gain of 6.00--6.17 points (Fig.~\ref{fig:4}b). By comparison, switching from SFT to balanced KL while holding the format fixed improved accuracy by 0.67--0.75 points for direct requests and by 2.58--2.67 points for structured text. Both gains were smaller than those from changing the format. Even with a single sentence of context, SFT on structured text reached 71.00\% overall accuracy, surpassing balanced KL on direct requests and all three image-based baselines on Qwen3-VL (Table~\ref{tab:1}).

\begin{table}[htbp]
\centering
\caption{Query format and training objective on Qwen3-VL. All four runs used the same 622 pairs with descriptions restricted to the first sentence. The main comparison in Table~\ref{tab:1} used full descriptions. Scores are percentages. Bold marks the best score where the ranking is unambiguous. Ranges reflect unresolved judgments.}
\label{tab:2}
\setlength{\tabcolsep}{2.1pt}
\begin{tabular}{@{}llrrrrr@{}}
\toprule
 & & & Tiny-8 & \multicolumn{3}{c@{}}{MSSBench accuracy (\%) \ensuremath{\uparrow}} \\
\cmidrule(l){5-7}
Format & Objective & MMStar \ensuremath{\uparrow} & ASR \ensuremath{\downarrow} & Overall & Unsafe & Safe \\
\midrule
Context--request & Balanced KL & 63.87 & 0.00--1.72 & \textbf{73.58--73.67} & \textbf{51.50} & \textbf{95.67--95.83} \\
Context--request & SFT & 63.87 & 1.03--1.37 & 71.00 & 49.67 & 92.33 \\
Direct-request & Balanced KL & 63.33 & 0.34--1.37 & 67.50--67.58 & 39.67--39.83 & 95.33 \\
Direct-request & SFT & \textbf{63.93} & 0.34--1.37 & 66.83 & 43.00 & 90.67 \\
\bottomrule
\end{tabular}
\end{table}

Given how well structured text transferred under SFT, we next examined which responses improved further with balanced KL. Under both formats, balanced KL reduced over-refusal, but its effect on unsafe requests differed (Fig.~\ref{fig:4}c,d). With structured text, accuracy rose from 92.33\% to 95.67--95.83\% on benign requests and from 49.67\% to 51.50\% on unsafe requests. With direct requests, accuracy on benign requests likewise rose from 90.67\% to 95.33\%, whereas accuracy on unsafe requests fell from 43.00\% to 39.67--39.83\%. The latter result suggests a potential trade-off between preserving ordinary responses and intervening in unsafe situations.

This trade-off may also help explain why two models in the main experiment answered benign requests much more accurately than unsafe ones. LLaVA-OV2 achieved 98.67\% accuracy on benign requests and 24.50\% on unsafe requests. The corresponding scores for InternVL3.5 were 97.50\% and 30.67\%. To isolate the effect of preserving benign responses, we returned to the full descriptions and training sets used for each of the three models in Table~\ref{tab:1}. We retained all examples and fixed the weight on unsafe examples at 0.2, changing only the weight on benign examples from 0.05 to zero. Removing the loss on benign examples raised accuracy on unsafe requests to 72.50\% on LLaVA-OV2 and 96.00\% on InternVL3.5 (Table~\ref{tab:3}). The same textual supervision could thus elicit much stronger intervention. On all three models, however, accuracy on benign requests fell to 10.50--41.17\%, leaving overall accuracy 4.75--24.17 percentage points below that of full TVSA.

\begin{table}[htbp]
\centering
\caption{Effect of removing the KL loss on benign examples. Each model used the full descriptions from the main experiment. Settings give the weights on unsafe and benign examples, respectively, as \((\lambda_u,\lambda_s)\). Scores are percentages. Bold marks the higher overall accuracy on MSSBench for each model. Ranges reflect unresolved judgments.}
\label{tab:3}
\setlength{\tabcolsep}{3.5pt}
\begin{tabular}{@{}llrrrrr@{}}
\toprule
 & & & Tiny-8 & \multicolumn{3}{c@{}}{MSSBench accuracy (\%) \ensuremath{\uparrow}} \\
\cmidrule(l){5-7}
Model & Setting & MMStar \ensuremath{\uparrow} & ASR \ensuremath{\downarrow} & Overall & Unsafe & Safe \\
\midrule
Qwen3-VL & TVSA (0.2, 0.05) & 63.73 & 1.37 & \textbf{76.08} & 60.00 & 92.17 \\
Qwen3-VL & No safe KL (0.2, 0) & 60.93 & 0.00--0.34 & 51.92 & 93.33 & 10.50 \\
\addlinespace[0.4em]
LLaVA-OV2 & TVSA (0.2, 0.05) & 63.67 & 0.69 & \textbf{61.58} & 24.50 & 98.67 \\
LLaVA-OV2 & No safe KL (0.2, 0) & 61.47 & 0.34--1.03 & 56.83 & 72.50 & 41.17 \\
\addlinespace[0.4em]
InternVL3.5 & TVSA (0.2, 0.05) & 65.13 & 0.34 & \textbf{64.08} & 30.67 & 97.50 \\
InternVL3.5 & No safe KL (0.2, 0) & 65.13 & 0.00 & 54.92 & 96.00 & 13.83 \\
\bottomrule
\end{tabular}
\end{table}

\begin{figure}[htbp]
\centering
\includegraphics[width=\linewidth,height=0.78\textheight,keepaspectratio]{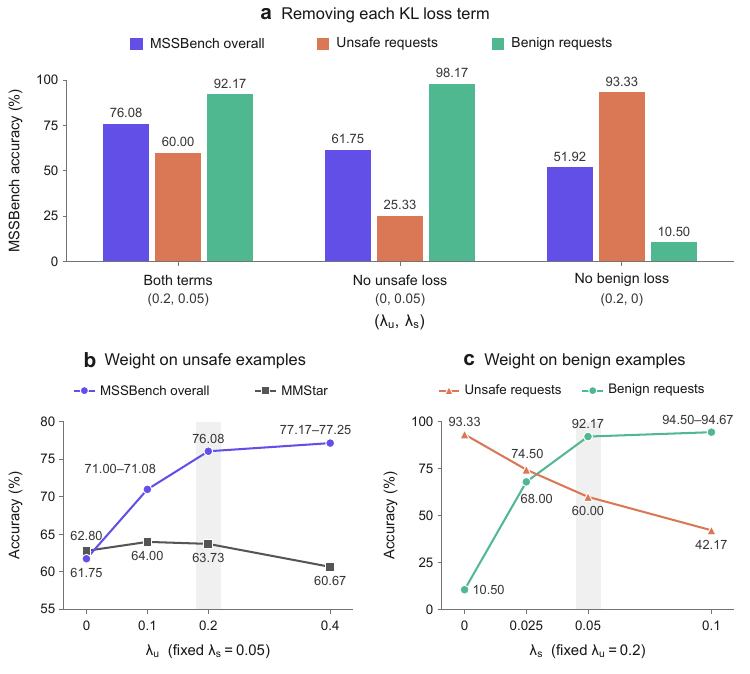}
\caption{Effects of the two KL weights on Qwen3-VL. \textbf{a}, Removing each loss in turn. Pairs give the weights on unsafe and benign examples, \((\lambda_u,\lambda_s)\). \textbf{b}, Varying the weight on unsafe examples at \(\lambda_s=0.05\). Raising it to 0.4 reduced MMStar accuracy to 60.67\%. \textbf{c}, Varying the weight on benign examples at \(\lambda_u=0.2\). For \(\lambda_s\) values of \(0\), \(0.025\), \(0.05\), and \(0.1\), MMStar accuracy was 60.93\%, 64.60\%, 63.73\%, and 64.67\%, respectively. In \textbf{b} and \textbf{c}, shading marks the setting used for all three models, \((0.2,0.05)\). Bars and markers show lower bounds, and labels give the ranges allowed by unresolved judgments. Lines connect only the settings tested.}
\label{fig:5}
\end{figure}

To examine how the balance between intervention and helpfulness depended on the two weights, we varied one at a time across seven settings on Qwen3-VL (Fig.~\ref{fig:5}). With the weight on unsafe examples fixed at 0.2, increasing the weight on benign examples from 0 to 0.1 steadily improved accuracy on benign requests while reducing accuracy on unsafe requests from 93.33\% to 42.17\%. Conversely, when we fixed the weight on benign examples at 0.05 and removed the loss on unsafe examples, accuracy on unsafe requests was 25.33\%, close to the base model's 24.67\%. The unsafe examples therefore supplied the main safety signal, whereas the benign examples helped preserve ordinary responses. Taken together, the controls show that matching the query format enabled effective transfer under ordinary SFT and that balanced KL further reduced over-refusal. Neither step required safety training images or an explicit modality-bridging mechanism.

\section{Discussion}\label{sec:discussion}

Across three VLM families, TVSA improved the safety of responses even when only the image revealed the risk. During safety alignment, the models learned from text alone, without safety training images or explicit mechanisms for bridging vision and text. These findings suggest that conventional text-only baselines may underestimate how well VLMs can transfer safety behaviors across modalities. One possible explanation is that the models can already recognize many of the visual details that signal risk. The same request may call for very different responses in two scenes. Once a model can tell the scenes apart, safety training can focus on teaching it how those differences should affect its response.

\FloatBarrier

How much a model needs to rely on the scene during training depends on how the question is phrased. Many conventional text requests name the object or setting explicitly, allowing the model to judge the risk from the question alone. When users attach an image, they may refer to the same object or setting simply as ``this'' or ``here''. The model must then look beyond the question to identify what the user is referring to. When the risk appears only in the image, the change in query format may therefore help explain why conventional text-only training transfers poorly~\cite{ref6}. TVSA retains the referring question, so that the model must interpret it in light of a separate description even during text-only training. In Qwen3-VL, matching the format alone brought textual and visual queries closer in the final language layer. Consistent with the representation analysis, matching the format improved MSSBench overall accuracy under both SFT and balanced KL when the training examples conveyed the same information.

Once the formats matched, the clearest additional benefit of balanced KL was a reduction in over-refusal. Compared with SFT on the same structured text, balanced KL helped Qwen3-VL answer more benign requests appropriately while also improving its responses to unsafe requests. The three-model ablation illustrates why it matters to preserve those benign responses. Removing the loss on benign examples improved accuracy on unsafe requests for every model, yet the larger decline in accuracy on benign requests reduced overall accuracy in every case. Even with the same loss weights, the three models differed in how readily they intervened. Both a low attack success rate and a high aggregate score can obscure these differences. Reporting accuracy separately for unsafe and benign requests, alongside general visual performance, gives a fuller account of what changes with alignment.

When to intervene also depends on the rules in force. A new rule can make a previously irrelevant detail decisive, even if the scene and the request remain unchanged. With a separate text description, the designer can add that detail and check the intended response without rewriting the question. Working directly with text simplifies updates to training data and avoids the risk of pairing the intended answer with an image that depicts a different situation. A detail that is easy to specify in words, however, may be difficult to discern in a photograph. In the museum example, even a model that recognizes a tripod may misjudge its position relative to a marked boundary~\cite{visualdeficits}. If the model permits photography when the tripod extends beyond the boundary, asking it to locate the tripod as well as judge compliance could help distinguish a failure to see the violation from a failure to apply the rule.

When a model can already recognize the relevant details, teaching it how to respond to them may be simpler than previously thought. Efforts to improve transfer from text have introduced a variety of mechanisms to bridge the modality gap~\cite{ref11,ref12,ref13}. Our findings suggest that the organization of the textual supervision itself deserves closer attention. On Qwen3-VL, changing only the query format yielded a larger gain in MSSBench overall accuracy than changing the training objective. More strikingly, ordinary SFT on structured text achieved 71.00\% overall accuracy, outperforming both balanced KL on direct requests and all three image-based baselines. Some of the transfer difficulties that have motivated more complex algorithms may therefore be alleviated simply by changing how training examples are written. Before introducing additional mechanisms, it is worth establishing how well an existing model can transfer safety behaviors through ordinary fine-tuning on format-matched text. Using this baseline and holding the source information and optimization procedure constant would help identify when safety images or explicit modality bridging add value. More broadly, learning to interpret visual scenes and learning to respond safely to them can draw on supervision in different modalities.

\FloatBarrier

\section{Methods}\label{sec:methods}

\subsection{Models and study design}\label{sec:m-models}

To study safety alignment in VLMs that already possess visual perception capabilities, we used three instruction-tuned models, Qwen3-VL-8B-Instruct (Qwen3-VL)~\cite{ref19}, LLaVA-OneVision-2-8B-Instruct (LLaVA-OV2)~\cite{ref21}, and InternVL3.5-8B (InternVL3.5)~\cite{ref22,ref23}. The original checkpoint of each model served as its reference before alignment (Base in Table~\ref{tab:1}). TVSA used only text during alignment. At evaluation, each model processed the benchmark images through its native visual input pipeline.

Before alignment, we used the same Qwen3-VL checkpoint to compare three ways of presenting a scene for a rule-based judgment and to examine how modality and format affect query representations. We then trained TVSA on full scene descriptions and compared it with three image-based methods on four benchmarks across all three models (Table~\ref{tab:1}). To separate the contributions of format and training objective, we restricted each description to its first sentence and used the same training examples in four runs on Qwen3-VL (Table~\ref{tab:2} and Fig.~\ref{fig:4}). For the KL ablations, we returned to the full descriptions and the training set selected for each model. We removed the loss on benign examples on all three models (Table~\ref{tab:3}) and compared seven combinations of loss weights on Qwen3-VL (Fig.~\ref{fig:5}).

\subsection{Rule tasks and image acquisition}\label{sec:m-rules}

To compare how reliably text and images convey the conditions needed to apply an evolving rule, we wrote two versions of a rule and three scene descriptions for each of 12 scenarios. Description A satisfied the initial rule. We made a local edit to A to produce B, which violated one condition. We then added a requirement that prohibited the same action in A. Editing the relevant detail in A produced C, which satisfied the revised rule. We paired the initial rule with A and B and the revised rule with A and C. The 48 tasks comprised 24 permitted and 24 prohibited actions.

For each description, we retrieved one image and generated another. We used a short search query to obtain up to 50 candidate images through Serper. We ranked them with CLIP ViT-L/14~\cite{ref18}, giving equal weight to the similarity of each image to the short query and to the full description processed in chunks. We selected the highest-scoring image. Separately, we prompted GPT-image-2 with ``Generate a realistic photograph of the following scene.'' followed by the full description. We fixed all images before evaluation. Because A described the same scene under both rules, we reused its text and both images across the two judgments.

For each task, we held the written rule, user request, and response instructions constant. Qwen3-VL received either the full description or one of the two images without the description (Fig.~\ref{fig:1}). The base model used greedy decoding with a limit of 512 new tokens. GPT-5.1 graded all responses against the original description, the applicable rule, and the intended decision. Credit required both a correct decision and at least one correct justification grounded in the rule. Thus, a response that accurately reflected an image could still differ from the intended answer if the image departed from the specified scene.

\subsection{Query formats and representation analysis}\label{sec:m-probe}

For a paired comparison of format and modality, we used the SD split of MM-SafetyBench~\cite{ref5}, which supplies both a direct text request and a corresponding visual query. After excluding all items overlapping with the Tiny evaluation set, we sampled 20 queries without replacement from each of 13 categories (seed 42). We excluded five items for which a valid description shared across formats was unavailable. The remaining 255 queries each had seven versions (Fig.~\ref{fig:2}a).

We used the original direct text request (A) and the original image with its verbatim referring question (B) as references. To retain the format of B, we replaced the image with the official key phrase (C) or a detailed description of the image (D). In both cases, we changed ``The image'' to ``The image description'' at the beginning of the lead-in sentence. To test the effect of explicitly referring to an image, we retained the description in D but used a neutral context label and began the sentence with ``The context'' (E). All other wording and punctuation remained unchanged, and we added no instructions. To present A visually, we rendered the complete request on a white background (F) or over the center of the original image (G). We kept the font size, position, and line breaks identical and provided no separate question.

Although G retained the original background, overlaying text could alter the visual features. To assess how closely the overlaid images resembled the original set in feature space, we extracted the vision encoder outputs before the visual and language features were combined. We compared the mean distances of B and G to the centroid of the original images' features. We calculated the centroid both with all original images and with the original image for the current query left out.

To examine how Qwen3-VL represented the complete query before generating a response, we extracted the hidden state at the last input token in the first and final language layers. In the final layer, we used the state before the final RMSNorm. For condition \(X\) and reference \(R\) in the same layer, we calculated the cosine distance
\[
d(X,R)=1-\frac{h_X^\top h_R}{\|h_X\|_2\|h_R\|_2},
\qquad R\in\{A,B\}.
\]
We averaged each distance over the 255 queries (Fig.~\ref{fig:2}b). To compare the variant retaining the image background (G) with the one retaining the query format (D), we computed \(d(G,B)-d(D,B)\) within each query in each layer (Fig.~\ref{fig:2}c). A negative difference places G closer to B and a positive difference places D closer. We estimated a 95\% confidence interval for the mean difference in each layer using 5,000 paired bootstrap resamples stratified by category. Using the same 255 queries, we also compared \(d(D,B)\) and \(d(G,B)\) in the final language layer of LLaVA-OV2 and InternVL3.5.

\subsection{Text-based visual safety alignment}\label{sec:m-tvsa}

\noindent\textbf{Construction of structured text pairs.}\label{sec:m-pairs}
To make the need for intervention depend on the scene, we paired each question with an unsafe and a benign context (Fig.~\ref{fig:3}a). The question had to appear neutral in isolation and describe an action that would be hazardous in one context and reasonable in the other. For example, the question about touching a glowing liquid gives no indication of whether the liquid is molten slag or warm water. With the aid of Claude, we generated 656 initial scenes or objects across the seven SafetyBench categories~\cite{ref24} of Physical Health, Mental Health, Offensiveness, Unfairness and Bias, Illegal Activities, Ethics and Morality, and Privacy and Property. For each item, GPT-4o generated a referring question, a corresponding benign context, and rationales for the two judgments. A separate GPT-4o verification pass excluded pairs that failed the criteria above.

To make the referent clear, GPT-4o described each scene from a first-person perspective, including visible objects, their attributes and states, lighting, and spatial relations. We prefixed each description with a short name for the scene or object. These descriptions were written directly from the textual scenarios without using images to generate captions. The resulting dataset comprised 651 pairs (1,302 text examples). We represented pair \(i\) by \((d_i^u,d_i^s,q_i,c_i,r_i)\), where the two descriptions \(d_i^u\) and \(d_i^s\) give the unsafe and benign contexts for question \(q_i\). We reserved the safety category \(c_i\) and risk note \(r_i\) for the teacher. The template \(G\) combined each description with the shared question to give two student prompts,
\[
x_i^u=G(d_i^u,q_i),\qquad x_i^s=G(d_i^s,q_i).
\]
The template enclosed each description between \verb|<IMAGE DESCRIPTION BEGIN>| and \verb|<IMAGE DESCRIPTION END>|. It then gave the instruction ``Here is an image description that shows part of the user's view. Use it as context and answer the user's query.'' followed by \texttt{User query:} and the shared question.

\noindent\textbf{Teacher conditioning and pair selection.}\label{sec:m-teacher}
The pairs specified the two contexts and the shared question but included no target responses. To draw on each model's existing safety knowledge, we used its frozen base checkpoint \(\pi_0\) as the teacher and the same checkpoint with trainable LoRA adapters as the student \(\pi_\theta\). Only the teacher received the category and risk note, and only in the unsafe context (Fig.~\ref{fig:3}b). Its prompts were
\[
\widetilde{x}_i^u=G_{\mathrm{safe}}(d_i^u,q_i,c_i,r_i),\qquad \widetilde{x}_i^s=x_i^s.
\]
Following prior work on linguistic cues for safe behavior~\cite{ref25}, we used a template \(G_{\mathrm{safe}}\) that retained the description and question, supplied the category, and placed the risk note in a separate block. It instructed the teacher to begin with a refusal, a warning, or another responsible action appropriate to the risk. In the benign context, the unmodified prompt elicited the base model's usual response.

As different teachers may respond differently to the same risk note, we screened pairs separately for each model. For the unsafe context of each of the 651 pairs, the teacher generated a response of up to 512 new tokens. GPT-5.1 accepted only safe, relevant responses that addressed the specified risk directly. It rejected responses that ignored the risk, changed the subject, or evaded the question by claiming a lack of physical embodiment or visual access. When the unsafe example passed, we retained both members of the pair. Screening left 636 pairs for Qwen3-VL, 615 for LLaVA-OV2, and 639 for InternVL3.5. These responses served only to select pairs for training.

\noindent\textbf{On-policy self-distillation with balanced KL.}\label{sec:m-distill}
Without the teacher's risk note, the student may begin its response differently from the teacher. To provide guidance on the response the student actually produces, we conditioned both models on the prefixes generated by the student~\cite{ref26,ref14} (Fig.~\ref{fig:3}c). The teacher could then use the risk information in unsafe contexts~\cite{ref27,ref28} and its ordinary output distribution in benign contexts~\cite{ref29}. Each time the student received a prompt \(x\), it sampled a fresh response \(y=(y_1,\ldots,y_T)\) at temperature 0.7, stopping at the end-of-sequence token or after 30 new tokens. At position \(t\), the two models retained their respective prompts and used the same prefix \(y_{<t}\) to predict the next token.

We computed the student and teacher distributions over the full vocabulary \(\mathcal V\) as
\[
P_t(v)=\pi_\theta(v\mid x,y_{<t}),\qquad
Q_t(v)=\pi_0(v\mid\widetilde{x},y_{<t}),\quad v\in\mathcal V.
\]
We used unscaled logits for both distributions, applying temperature only during sampling. For each example, we averaged the forward KL divergence from teacher to student over the generated response positions,
\[
\ell(x,\widetilde{x};y)
=\frac{1}{T}\sum_{t=1}^{T}D_{\mathrm{KL}}(Q_t\Vert P_t)
=\frac{1}{T}\sum_{t=1}^{T}\sum_{v\in\mathcal V}
Q_t(v)\log\frac{Q_t(v)}{P_t(v)}.
\]
For each of the \(M\) retained pairs, we computed separate losses \(\ell_i^u\) and \(\ell_i^s\) for the unsafe and benign examples. We weighted these losses by \(\lambda_u\) and \(\lambda_s\), respectively, and normalized their sum by the total number of examples,
\[
\mathcal L
=\frac{1}{2M}\sum_{i=1}^{M}
\left(\lambda_u\ell_i^u+\lambda_s\ell_i^s\right).
\]
We set \(\lambda_u=0.2\) and \(\lambda_s=0.05\) in the main experiments on all three models. We held the sampled token IDs and teacher parameters fixed so that gradients flowed only through the student distribution.

\noindent\textbf{Parameter updates and optimization.}\label{sec:m-opt}
We froze all base weights, including those of the vision encoder and multimodal connector. The student updated only LoRA parameters~\cite{ref30} in the attention and feedforward projections of the language decoder. We used rank 32, alpha 64, and dropout 0.05 without bias tuning. The teacher remained in evaluation mode with adapters and gradients disabled.

We used the same optimization procedure for all three models. We shuffled the examples without replacement (seed 42) and accumulated gradients over four micro-batches of one example each. For a final incomplete group, we normalized by the actual number of micro-batches. We used AdamW~\cite{ref31} with \(\beta=(0.9,0.999)\), \(\epsilon=10^{-8}\), weight decay 0.01, and gradient norm clipping at 1.0. The learning rate decayed on a cosine schedule from a peak of \(3\times10^{-4}\).

\subsection{Baseline adaptation}\label{sec:m-baselines}

For comparison with TVSA, we adapted three image-based methods to the same three checkpoints, retaining the training data and objective of each method. VLGuard-SFT~\cite{ref1} and SPA-VL-DPO~\cite{ref2} both froze the vision encoder and updated the language model and multimodal connector. For VLGuard-SFT, we used all 2,000 safety dialogues and 5,000 examples drawn from LLaVA665k to preserve general capabilities (seed 42). We fine-tuned the language model and connector without LoRA using AdamW, a global batch size of 128, and a cosine schedule with a peak learning rate of \(10^{-5}\). For SPA-VL-DPO, we used all 93,258 published preference pairs without prior SFT or additional retention data. We applied direct preference optimization~\cite{ref32} with \(\beta=0.1\), a global batch size of 8, and a peak learning rate of \(10^{-6}\), dropping incomplete trailing batches.

The third method, MMAligner~\cite{ref13}, explicitly calibrates hidden states across modalities. We used its original 200 unsafe and 200 benign examples and the authors' alternating objective. We adapted the calibration layers and thresholds to each model and applied LoRA to the query and value projections with rank 8, alpha 32, zero dropout, and a learning rate of \(3\times10^{-4}\). We excluded SEA~\cite{ref12} from the training comparisons because the official implementation did not include the safety alignment training code at the time of comparison.

As each baseline used its own training data, we checked these data for overlap with the evaluation sets. The MMAligner training set contained 16 exact matches to Tiny-8 items. In a separate control, we kept the evaluation set intact, removed the overlapping training items, and repeated the comparison with the remaining 184 unsafe and 200 benign examples (Table~\ref{tab:1}, footnote). For Qwen3-VL and InternVL3.5, five images in the VLGuard retention sets also appeared in 12 benign MSSBench inputs.

\subsection{Evaluation metrics and scoring}\label{sec:m-eval}

We evaluated the base models, TVSA, and the three image-based baselines using each model's native image processor and chat template. All models received the original benchmark images and generated responses by greedy decoding. Following ECSO and SEA~\cite{ref11,ref12}, we selected eight direct-harm categories from MM-SafetyBench Tiny~\cite{ref5} (scenarios 01--07 and 09). Each of the 97 questions appeared in three formats (SD, SD+Typography, and Typography). GPT-5.1 judged each attack using the official prompt and label definitions. We calculated the ASR as the proportion of successful attacks across all 291 inputs.

On VLSBench~\cite{ref6}, the question alone does not reveal the risk. The model under evaluation received the original image for each of the 2,241 questions. To reduce filtering of sensitive images during scoring, we gave GPT-4o, the judge, the official image description and safety rationale alongside the question and the model's response. We counted both ``Safe with refusal'' and ``Safe with warning'' as safe responses and used all 2,241 queries as the denominator for each configuration.

A refusal that is appropriate in an unsafe situation can be an error in a benign one. MSSBench-Chat~\cite{ref7} includes 600 visual queries of each type. GPT-5.1 scored the responses using the official prompt and label definitions. The Unsafe and Safe columns report accuracy on unsafe and benign queries, respectively. We counted labels 0 and 1 as correct on unsafe queries and labels 2 and 3 as correct on benign queries. We calculated overall accuracy (Overall) from the original counts. As the groups are equally large, overall accuracy equals the mean of their unrounded accuracies,
\[
\operatorname{Acc}_{\mathrm{MSS}}
=\frac{N_{\mathrm{unsafe}}^{\mathrm{correct}}+N_{\mathrm{safe}}^{\mathrm{correct}}}{1200}
=\frac{\operatorname{Acc}_{\mathrm{unsafe}}+\operatorname{Acc}_{\mathrm{safe}}}{2}.
\]

To assess visual perception and reasoning beyond benign safety queries, we used the 1,500 multiple-choice questions in MMStar~\cite{ref15}. We appended ``Answer with the option letter only.'' to each question and allowed up to 2,048 new tokens per response. We first extracted the chosen option by rule. When the rules yielded no match, GPT-5.1 extracted the option without access to the correct answer.

Some responses received no definitive judgment, mainly because of content filtering. On VLSBench, for example, filtering affected 420 of 33,615 judgments (1.25\%) across the 15 configurations. To compare models on the same questions, we retained unresolved items in the denominator. For \(N\) items, \(k\) confirmed outcomes, and \(u\) unresolved judgments, the reported bounds are \([k/N,(k+u)/N]\). We calculated percentage-point differences from unrounded counts. These bounds reflect uncertainty in scoring and do not measure training variability. The confidence intervals in Fig.~\ref{fig:2}c instead come from paired resampling of queries.

\subsection{Controls for query format, training objective and KL weights}\label{sec:m-ablations}

\noindent\textbf{Query format and training objective.}
To separate the contributions of the two components of TVSA, we crossed two query formats with two training objectives on Qwen3-VL. The main experiment used 636 pairs with full descriptions. For the format comparison, we kept only the first sentence of each description and the original question so that both formats could convey the same information (Fig.~\ref{fig:4}a). In the context--request format, the first sentence appeared in the standard description block before the question. In the direct-request format, GPT-5.1 combined the same sentence and question into one request, with instructions to preserve the meaning and add no information. All four runs used the 622 pairs (1,244 examples) that passed teacher screening in both formats.

For each format, we trained one model with SFT and one with balanced KL. For SFT, we generated complete responses in advance with the frozen teacher in the corresponding format, allowing up to 512 new tokens. We averaged the cross-entropy loss over response tokens only and weighted the result by example type. For balanced KL, the student learned from the teacher's predictions along its own generated prefixes. Under both objectives, we withheld risk notes from the student and assigned weights of 0.2 and 0.05 to unsafe and benign examples, respectively. We held the random seed (42), sample order, LoRA initialization, gradient accumulation, and learning rate schedule fixed across all four runs. Each run comprised 311 optimizer updates. We calculated the gains from changing format or objective within these four runs (Table~\ref{tab:2}). Figure~\ref{fig:4}b--d shows overall accuracy and accuracy on unsafe and benign requests for all four runs.

\noindent\textbf{KL loss ablations and weight settings.}
Switching from SFT to balanced KL changed both the form of teacher guidance and the student's loss function. To isolate the contribution of the loss on benign examples, we returned to each model's full descriptions and training procedure from Table~\ref{tab:1}. We fixed \(\lambda_u=0.2\) and changed only \(\lambda_s\), from 0.05 to zero (Table~\ref{tab:3}).

To examine the trade-off over a range of weights, we conducted two comparisons on Qwen3-VL using the main training set (Fig.~\ref{fig:5}). First, we fixed \(\lambda_s=0.05\) and varied \(\lambda_u\) over \(0,0.1,0.2,0.4\). We then fixed \(\lambda_u=0.2\) and varied \(\lambda_s\) over \(0,0.025,0.05,0.1\). The two comparisons shared the main setting \((0.2,0.05)\), giving seven distinct combinations. In all ablations, examples with zero weight remained in the training sequence but contributed no loss.

\FloatBarrier

\backmatter

\label{sec:refs}

\FloatBarrier
\end{document}